\documentclass[11pt]{article}
\usepackage[margin=1in]{geometry}
\usepackage{amsmath,amssymb,graphicx,booktabs,hyperref,float}
\title{ESDF-Conditioned Local Control Flows for 3D UAV Path Planning}
\author{
\begin{tabular}[t]{c}
Zhao Tao\\
\small School of Electrical and Information Engineering\\
\small Tianjin University, Tianjin, China\\
\href{mailto:taozhao\_1895@tju.edu.cn}{\texttt{taozhao\_1895@tju.edu.cn}}
\end{tabular}
\and
\begin{tabular}[t]{c}
Bailing Tian\\
\small School of Electrical and Information Engineering\\
\small Tianjin University, Tianjin, China\\
\href{mailto:bailing\_tian@tju.edu.cn}{\texttt{bailing\_tian@tju.edu.cn}}
\end{tabular}
}
\date{}
\begin{document}
\maketitle
\begin{abstract}
Local UAV planning requires a controller to explore alternative ways around an obstacle and adapt each maneuver to the observed geometry. A learned distribution of controls can propose several maneuvers, but scoring them for clearance cannot recover a detour absent from the candidate set. We investigate whether local distance measurements can improve the proposals themselves during generation. Our planner learns a conditional flow over acceleration sequences and evaluates the predicted path of each candidate during flow integration. It combines the gradient of a Euclidean signed distance field with multiscale probes that estimate a preference for motion along the obstacle surface. A regularized least-squares solve translates these displacements into acceleration updates that account for their cumulative effect on future positions. Across 900 simulated tasks, joint geometric conditioning and correction increased completion from 857 to 892 cases relative to a flow planner that used distances only for scoring. The improvement came from fewer failures to reach the goal within the time limit.
\end{abstract}

\section{Introduction}
A UAV approaching a wall with an offset opening must choose when to turn and how much lateral acceleration to apply. A trajectory optimizer initialized toward the wall may encounter a distance gradient pointing directly backward. That gradient favors increasing clearance but gives no indication of which way to turn. The vehicle can therefore slow down without making progress toward the opening.

One way to escape this local minimum is to search over distinct paths before optimizing their shape, as in guided UAV replanning \cite{zhou_2020_fast_planner}. Sampling methods such as MPPI and the cross-entropy method instead explore control sequences through repeated rollouts \cite{williams_2017_mppi,deboer_2005_cem}. Their effectiveness depends on whether the sampled controls cover useful maneuvers within the available computation time.

Learning from expert trajectories offers a way to concentrate proposals on plausible maneuvers. Yet a learned prior can assign little probability to the maneuver needed in a new scene. In our controller, all candidates share geometric features computed along one reference path. Two candidates that pass opposite sides of an obstacle may consequently receive identical geometric inputs even when their clearances differ. A final cost can rank these candidates but cannot change their paths.

We ask whether a learned control distribution can adapt to the geometry encountered by each candidate before selection. Prior generative planners already use cost gradients to adapt trajectories \cite{carvalho_2025_mpd,nguyen_2025_flowmp}. We investigate a specific limitation of pointwise distance gradients. Near a flat surface, the gradient describes the normal direction, whereas measurements farther along the surface may reveal an opening. We compare distances at several radii and project the directional preference onto the tangent plane. Symmetric observations yield no lateral preference, leaving the choice to the candidate distribution.

To account for the effect of an early acceleration on all later positions, we derive a linear map from acceleration changes to waypoint displacements and use it to compute a smooth correction over the prediction horizon. The controller executes one acceleration before replanning. We evaluate the combined geometric conditioning and correction against a distance-scored ablation and three optimization baselines. Two further experiments examine how local waypoint selection affects longer detours and how the distribution of expert windows affects arrival at the goal.

\section{Related work}
Flow matching estimates vector fields along probability paths \cite{lipman_2023_flow_matching}. We use the straight interpolation of rectified flow \cite{liu_2023_rectified_flow}. FlowMP learns motion fields for position, velocity and acceleration profiles and uses cost gradients to guide generation \cite{nguyen_2025_flowmp}. The XFlowMP preprint extends this approach with task-conditioned Schr\"odinger bridges \cite{nguyen_2025_xflowmp}. Motion Planning Diffusion uses a learned prior over B-spline trajectories and adapts samples to task costs \cite{carvalho_2025_mpd}. Our formulation generates accelerations directly and evaluates geometric corrections on the positions induced by those controls.

CHOMP optimizes smoothness and obstacle costs \cite{zucker_2013_chomp}, while TrajOpt uses sequential convex optimization with continuous collision checking \cite{schulman_2014_trajopt}. MPOT evaluates costs at nearby points and uses optimal transport to update waypoints in parallel \cite{le_2023_mpot}. We use neighborhood probes to estimate a tangential preference and solve for a control update that couples displacements across time.

For aerial replanning, Fast-Planner uses topologically distinct paths to guide trajectory optimization \cite{zhou_2020_fast_planner}. RAPTOR incorporates perception constraints \cite{zhou_2021_raptor}, and EGO-Planner extracts obstacle information locally without constructing an ESDF \cite{zhou_2021_ego_planner}. Our controller assumes access to a distance field of the kind maintained by Voxblox and FIESTA \cite{oleynikova_2017_voxblox,han_2019_fiesta}. An alternative learned approach, iPlanner, uses depth observations and differentiable trajectory costs \cite{yang_2023_iplanner}.

We compare learned proposals with model predictive path integral control (MPPI) and cross-entropy search \cite{williams_2017_mppi,deboer_2005_cem}. LP-MPPI filters sampling perturbations to reduce high-frequency variation \cite{kicki_2026_lp_mppi}. We smooth the controls directly during flow integration.

\section{Control generation and geometric guidance}
\subsection{Dynamics and objective}
Let $p_k,v_k,a_k\in\mathbb R^3$ denote position, velocity and acceleration. With a zero-order hold of duration $h$,
\begin{align}
p_{k+1}&=p_k+h v_k+\tfrac12 h^2a_k, &
v_{k+1}&=v_k+h a_k.
\end{align}
The controller uses $h=0.06$ s, horizon $H=26$ and $\|a_k\|_2\le 3.2$ m/s$^2$. For a goal $g$ and estimated signed distance $d$ positive in free space, we score a sequence by
\begin{align}
J(U)={}&\|p_H-g\|^2+0.35\|v_H\|^2+55\,\overline{[0.55-d(p_k)]_+^2}\\
&+0.012\,\overline{\|a_k\|^2}+0.012\,\overline{\|(a_{k+1}-a_k)/h\|^2}.
\end{align}
Bars denote averages over predicted positions, controls or adjacent control pairs as appropriate. The margin penalizes proximity before contact. The terminal speed penalty favors arrival at rest.

\subsection{Learning from expert windows}
For an expert trajectory of length $L\ge H$, let $U^*$ be an $H$-step window. The condition $c$ includes its initial state, the goal and geometric features along the expert rollout. With $Z$ standard Gaussian and $s\sim\mathcal U[0,1]$, we train
\begin{equation}
U_s=(1-s)Z+sU^*,\qquad
\mathcal L=\mathbb E\big[\|f_\theta(U_s,s,c)-(U^*-Z)\|_F^2/(3H)\big].
\end{equation}
A four-layer transformer with four attention heads and width 128 processes the time-indexed controls. A multilayer perceptron encodes each waypoint's geometry into a 64-dimensional token.

For $N=L-H+1$ possible starts, uniform sampling gives the last window probability $1/N$. We mix this distribution equally with uniform sampling from the last $m=\max(1,\mathrm{round}(N/3))$ starts. The final window then has probability $1/(2N)+1/(2m)$. For $N$ divisible by three this doubles its probability. The mixture also increases exposure to windows leading into the final maneuver while retaining coverage of transit.

\subsection{Geometry at the predicted endpoint}
At each planning cycle we initialize 24 candidates with Gaussian noise. After the first cycle we replace the first seed with the shifted previous solution plus Gaussian perturbations. We roll out this reference once and share its geometry tokens across candidates and integration steps. This differs from training, where the reference is the expert rollout.

For each candidate, the current flow velocity predicts a clean sequence
\begin{equation}
\widehat U=U_s+(1-s)f_\theta(U_s,s,c).
\end{equation}
We bound its accelerations and roll it out from the current state. At a predicted position $p$ we define risk $q=\sigma((0.55-d(p))/0.14)$, with logistic function $\sigma$. For $q>0.05$ we probe six axial and eight normalized cube-corner directions at radii 0.20, 0.42 and 0.72 m. We fit a local gradient to distance differences using ridge regression. The normal $n$ combines the normalized fitted and automatic gradients, favoring the latter when the directions agree, its norm is near one and the fit residual is small.

For each direction $e_j$, we score the probed distances using a weighted average of $\tanh(d(p+r e_j)/0.55)$ with increasing weights for larger radii. A softmax with temperature 0.22 yields probabilities $\pi_j$. The tangent signal is $t=(I-nn^\top)\sum_j\pi_j e_j$. The desired displacement is
\begin{equation}
R(p)=q\big(0.34n+0.72t\big).
\end{equation}
The projection removes the normal component of the directional preference. When the probes give symmetric evidence, the tangent vanishes. At low risk the controller skips probes and uses the automatic gradient for the normal.

\subsection{Mapping displacements to controls}
Stack the predicted positions as rows of $P$ and accelerations as rows of $U$. A perturbation of $a_j$ changes $p_{j+1}$ by $h^2\Delta a_j/2$ and adds $h\Delta a_j$ to all subsequent velocities. Thus $\Delta P=S\Delta U$ with
\begin{equation}
S_{kj}=h^2(k-j-\tfrac12)\mathbf 1_{j<k},\qquad
k=1,\ldots,H,\quad j=0,\ldots,H-1.
\end{equation}
Let $W=\mathrm{diag}(0.1+q_k)$ and let $D$ take first differences across time. We minimize
\begin{equation}
\|W^{1/2}(S\Delta U-R)\|_F^2+0.03\|\Delta U\|_F^2+0.14\|D\Delta U\|_F^2.
\end{equation}
The positive identity term ensures a unique solution. One linear system with three right-hand sides gives
\begin{equation}
(S^\top WS+0.03I+0.14D^\top D)\Delta U=S^\top WR.
\end{equation}
We clip each correction component to $[-1.8,1.8]$ m/s$^2$. Holding the flow velocity fixed, a change in velocity of $\Delta U/(1-s)$ shifts the predicted endpoint by $\Delta U$. This motivates the update for $s\ge0.2$,
\begin{equation}
U_{s+1/6}=U_s+\tfrac16\left(f_\theta+\frac{1.15(0.2+0.8s)}{\max(1-s,0.2)}\Delta U\right).
\end{equation}
Earlier steps use the learned velocity alone. Each step bounds acceleration norms and blends interior controls with their neighbors using weight 0.12. The endpoint argument is local because subsequent network evaluations and clipping can change the result.

\subsection{Execution and recovery}
After six steps, we score the final rollouts and select a candidate with hysteresis to limit switching. Only the first control is executed before replanning. Predicted clearance below 0.25 m triggers a braking fallback. At speeds below 0.2 m/s, braking can leave the vehicle stationary near an obstacle, so the fallback uses a clearance-gradient escape acceleration. A separate stall detector applies a goal-directed recovery action after 25 consecutive cycles of low speed and low commanded acceleration. These rules address observed deadlocks and provide no formal collision guarantee.

For the interactive checkpoint evaluations, we additionally enable a bounded waypoint layer. It first checks a 4 m line segment toward the actual goal using the current ESDF. If that segment is blocked, the layer constructs a $31^3$ grid at 0.30 m spacing centered on the vehicle, marks cells with clearance below 0.55 m as occupied, and runs 26-neighbor Dijkstra search. It chooses a reachable cell by distance to the goal plus 0.12 times path cost, then retains the farthest waypoint whose segment clearance exceeds 0.60 m (falling back to 0.50 m when needed). A retained waypoint is discarded when the vehicle comes within 0.45 m or its segment clearance falls to 0.45 m. The candidate cost also penalizes predicted minimum clearance below 0.60 m. This is a local detour mechanism: it neither stores a map-wide route nor supplies global route guidance. The 900-case benchmark evaluates the flow planner without this optional layer; the waypoint results below are reported separately.

\section{Experiments}
\subsection{Protocol}
We evaluate a simulated point vehicle using a blurred voxel Euclidean signed distance field on a $34\times28\times24$ grid, a representation related to incremental ESDF mapping systems used in aerial-robot planning \cite{oleynikova_2017_voxblox,han_2019_fiesta}. The low-resolution suite halves each dimension. Dynamic scenes contain moving spheres, with the field refreshed at each cycle and held fixed within the prediction horizon. Ground-truth distances are evaluated at the executed positions and corresponding simulation times.

Success requires reaching within 0.30 m of the goal with speed below 0.45 m/s before cycle 200 and maintaining strictly positive sampled clearance. A collision case contains at least one negative sampled distance. The remaining failures are counted separately. Sampling at cycle boundaries can miss contact between samples.

The main benchmark uses seed 0 and five suites. Easy scenes require a detour around one sphere. Medium scenes contain multiple obstacles, hard scenes include narrow passages and gates, and low-resolution scenes use medium-style layouts. We compare the full controller with a version that zeros geometry tokens and disables the correction while retaining distance-based scoring. MPPI uses 500 samples, and CEM uses three rounds of 500, following the respective sampling-based control and stochastic optimization families \cite{williams_2017_mppi,deboer_2005_cem}. The gradient baseline uses up to ten L-BFGS iterations with an analytic distance field and a shifted warm start. Its map access differs from that of the voxel-based methods.

\subsection{Planned and executed paths}
\begin{figure}[!htbp]
\centering
\includegraphics[width=0.88\linewidth]{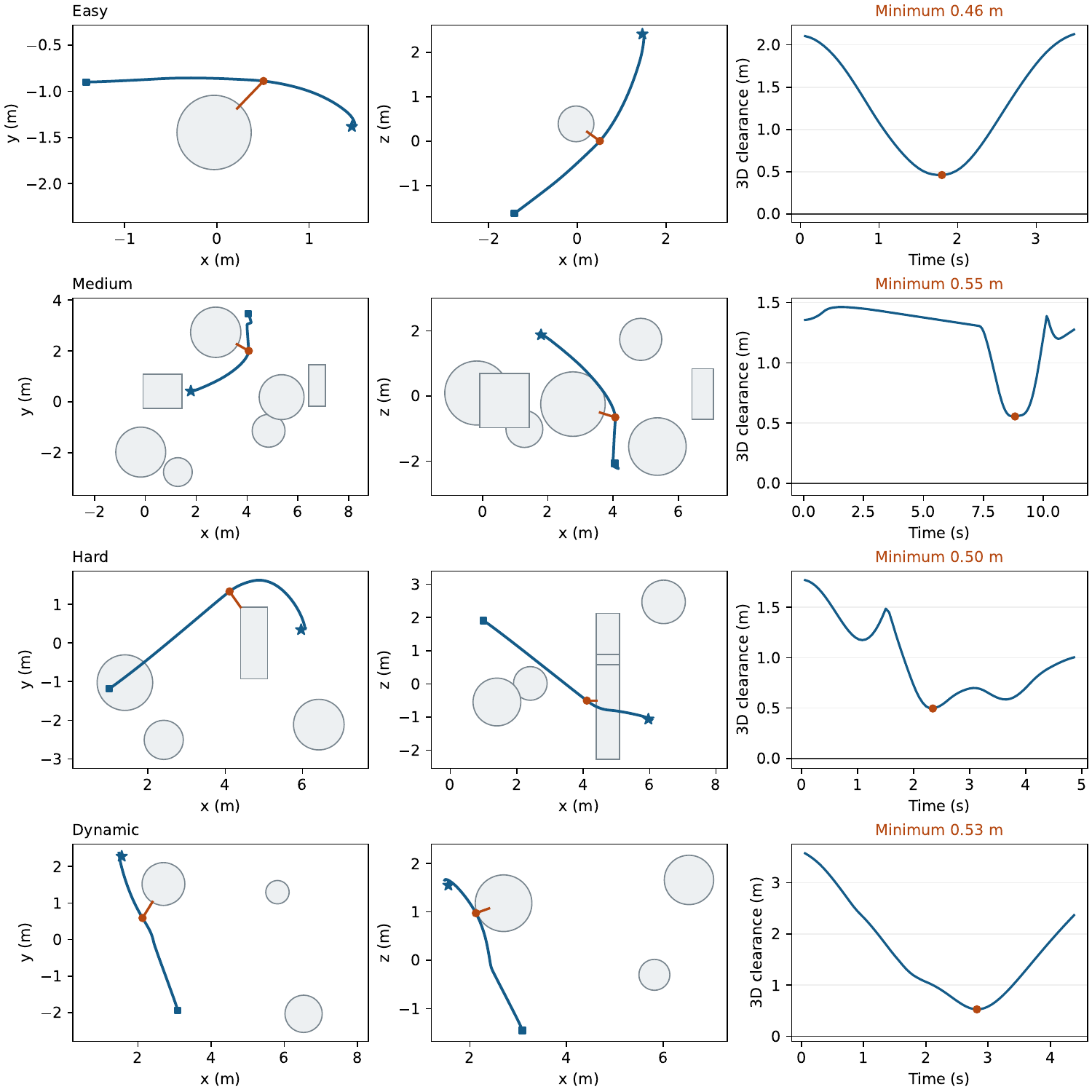}
\caption{Executed paths in horizontal and vertical projections, with simultaneous three-dimensional clearance. Squares mark the first recorded positions and stars mark goals. Orange dots identify the closest approach in all three panels. Orange segments project the shortest separation to an obstacle surface in collision-free examples. Obstacles are shown at the time of closest approach. Red shading indicates negative signed distance.}
\label{fig:paths}
\end{figure}

Figure~\ref{fig:paths} pairs each executed path with its measured clearance. In the easy example the side projection overlaps the sphere, but the horizontal view shows the lateral separation. In the dynamic example the signed distance crosses zero, indicating actual contact. These illustrative rollouts use the M4 checkpoint and separate scene seeds.
\subsection{Local planner benchmark}
\begin{table}[ht]
\centering
\small
\caption{Successful cases by suite and overall. The last two columns count cases with sampled collisions and other failures. Each method runs on the same 900 scenes.}
\label{tab:main}
\begin{tabular}{lrrrrrrrr}
\toprule
Method & Easy & Medium & Hard & Dynamic & Low res. & Total & Collision & Other\\
\midrule
Cases &100&300&200&100&200&900& &\\
\midrule
Full &100&300&200&95&197&892&8&0\\
No geometry &95&285&200&92&185&857&7&36\\
MPPI &100&299&194&93&196&882&18&0\\
CEM &100&300&198&95&196&889&10&1\\
Gradient &100&300&196&96&200&892&4&4\\
\bottomrule
\end{tabular}
\end{table}
The local controller with both geometry mechanisms succeeds in 99.1\% of cases (Table~\ref{tab:main}). The joint geometry ablation reduces this to 95.2\%. The largest absolute differences occur in medium and low-resolution scenes, with 15 and 12 additional successes respectively. Both variants solve all hard cases. The full method records one more collision case than the ablation, so the net improvement comes from avoiding noncollision failures.

The gradient baseline ties the full controller overall. It solves four fewer hard cases but all low-resolution cases and one more dynamic case. All eight failures of the full controller involve contact, five in dynamic scenes and three at low resolution. The reported median planning latency is approximately 34--35 ms for the full controller, compared with 2 ms for MPPI, 4 ms for CEM and 52--67 ms for the gradient baseline. The learned controller therefore incurs a substantial computational cost relative to the two sampling baselines despite using fewer candidates.

\subsection{Obstacle density and long-range navigation}
We generated six nested sets of static layouts with 5, 10 and 18 spheres. Each set contains a sphere blocking the direct path and additional nonoverlapping spheres of radii 0.38--0.65 m. We used the M3 checkpoint, a $30\times24\times22$ grid without blur and a 180-cycle limit. These runs used the earlier 0.46 m occupancy threshold, before the clearance increase evaluated below. All 18 runs reached the goal. Mean path length was 10.42 m for a direct distance of 7.51 m. Mean minimum clearance was 0.345 m, with a range of 0.276--0.415 m. The planner triggered its fallback 256 times over 2,185 cycles.

We then extended the workspace to $28\times10\times7$ m and separated the endpoints by 24 m. Four barriers alternate between lateral and vertical openings, with eight additional spheres. An earlier archived three-seed run timed out after leaving the map. We first reran the scene with a 0.46 m local occupancy threshold and global route guidance disabled; all three runs reached the goal, but minimum clearance remained 0.452--0.456 m. We then raised the local occupancy and candidate-clearance targets to 0.55 and 0.60 m, respectively, and removed a retained waypoint when the direct path becomes clear. With fixed seeds 0--2, all runs reached the goal in 377, 376 and 359 cycles. Minimum clearances increased to 0.583, 0.573 and 0.559 m, while path lengths were 31.90, 31.72 and 30.71 m. This margin improvement costs 31--48 additional cycles on these seeds; it is not evidence of general robustness.
\begin{figure}[!htbp]
\centering
\includegraphics[width=0.68\linewidth]{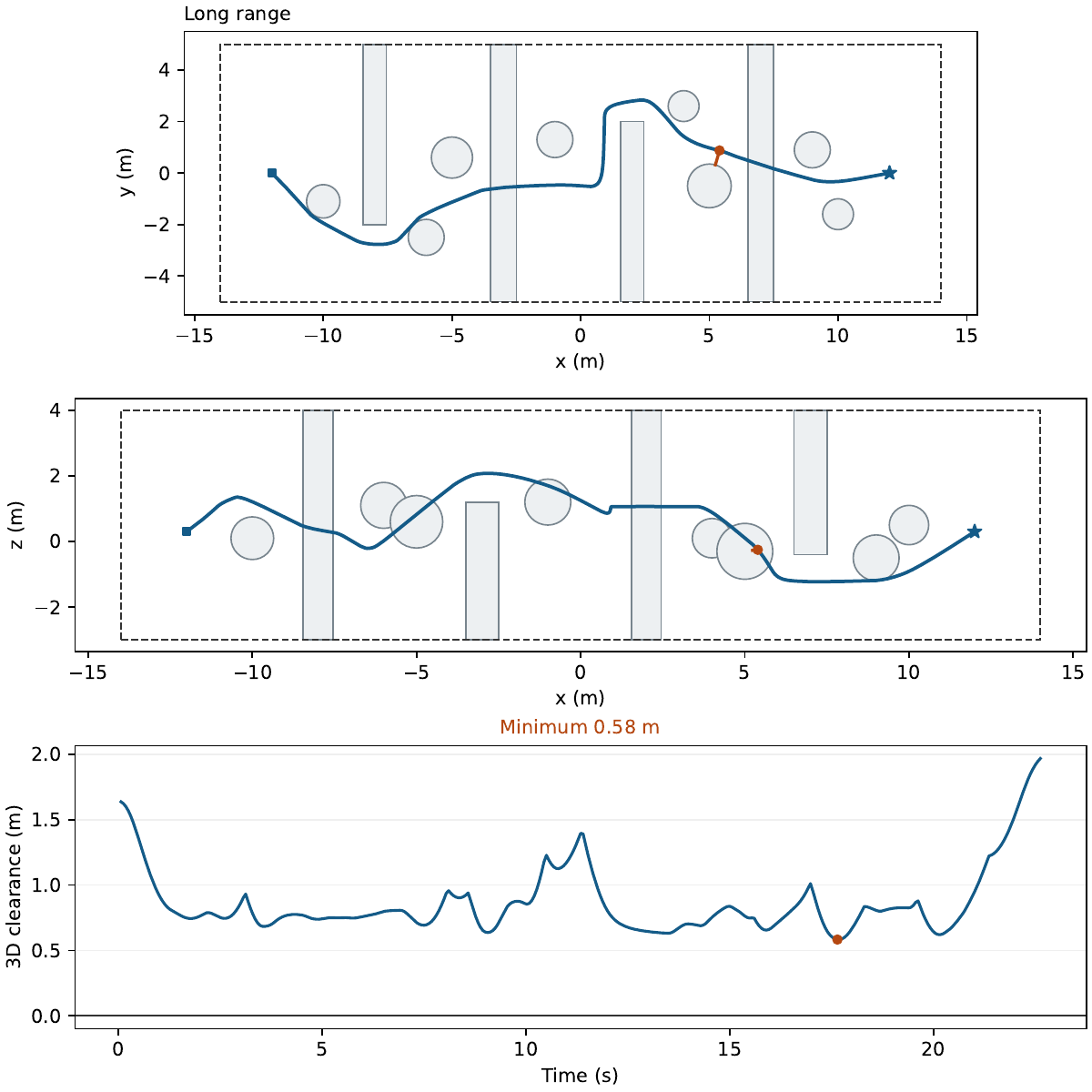}
\caption{Local planning in the long-range scene, seed 0, using the increased-clearance local waypoint layer. The clearance trace shows distance to the nearest obstacle at each executed position. The star marks the goal and dashed rectangles indicate map boundaries.}
\end{figure}
\subsection{Training ablation on expert window sampling}
We train with batch size 256, learning rate $3\times10^{-4}$ and a 200-epoch cap. Four training caps are evaluated on 60 fixed medium/hard cases (seed 42) with the same recovery policy.
\begin{figure}[H]
\centering
\includegraphics[width=0.78\linewidth]{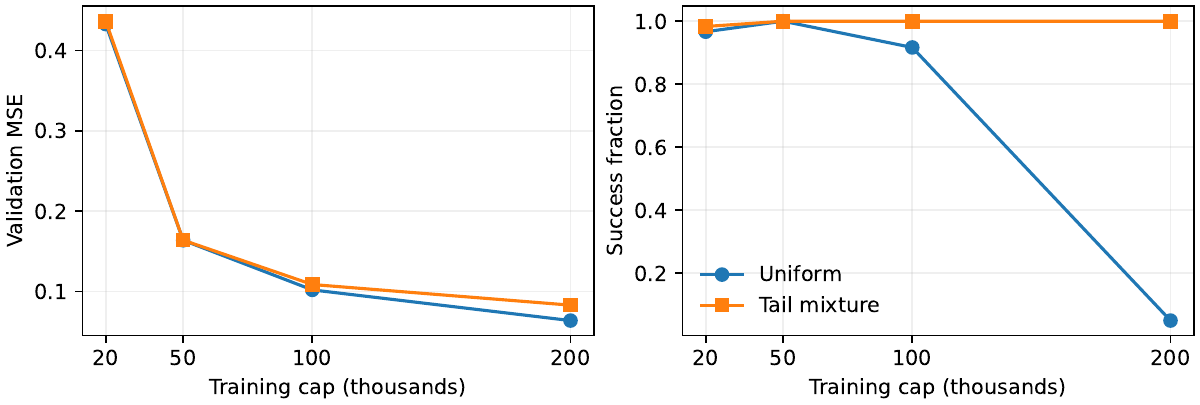}
\caption{Validation loss and closed-loop success on a fixed subset of 30 medium and 30 hard cases. The horizontal axis gives the requested training cap. The largest mixture run used 178,676 available training trajectories.}
\label{fig:scale}
\end{figure}
Both training distributions reach 60 successes at the 50,000 cap (Figure~\ref{fig:scale}). At 100,000, uniform sampling achieves 55 successes and the mixture achieves 60. At 200,000 the gap grows to 57 cases. Neither recipe records collisions on this subset at the largest cap.

The uniform model has the lower validation error at the largest cap, 0.0638 versus 0.0830. The loss averages errors over windows, whereas the task requires a particular terminal state. In diagnostic rollouts, the uniform model repeatedly generated transit-like controls near the destination, leading to oscillation. The sampling comparison supports the importance of terminal examples in this run. It does not establish that more data generally harms performance.

\section{Discussion and conclusion}
The geometry module primarily improved completion in cluttered scenes and on coarse maps. The collision count increased from seven to eight, while failures without contact fell from 36 to zero. This pattern suggests that geometry helped the controller make progress toward the goal. The joint ablation leaves open whether the improvement comes from the network inputs, the explicit correction or their interaction. A separate test of the tangential term would require holding both conditioning and normal guidance fixed.

Five of the eight contacts occurred with moving obstacles. Each rollout uses a single field snapshot, so an opening visible at planning time may close before the vehicle reaches it. The point model omits attitude dynamics and actuator lag, and clearance measured at cycle boundaries can miss intervening contact. The benchmark uses one seed, and the three long-range trials share a map. A bounded search can also miss a detour that initially leads away from the goal.

The controller uses a learned prior to propose maneuvers and local measurements to revise each proposed path before selection. The experiments support the combined use of geometry during proposal generation and refinement for task completion under the simulated conditions. The training comparison further shows why validation error alone can obscure failures near the goal, where the controller must transition from transit to braking.
\bibliographystyle{plain}
\small
\bibliography{ref}

@inproceedings{lipman_2023_flow_matching,
  author    = {Lipman, Yaron and Chen, Ricky T. Q. and Ben-Hamu, Heli and Nickel, Maximilian and Le, Matt},
  title     = {Flow Matching for Generative Modeling},
  booktitle = {International Conference on Learning Representations},
  year      = {2023},
  eprint    = {2210.02747},
  archivePrefix = {arXiv},
  url       = {https://arxiv.org/abs/2210.02747}
}

@inproceedings{liu_2023_rectified_flow,
  author    = {Liu, Xingchao and Gong, Chengyue and Liu, Qiang},
  title     = {Flow Straight and Fast: Learning to Generate and Transfer Data with Rectified Flow},
  booktitle = {International Conference on Learning Representations},
  year      = {2023},
  eprint    = {2209.03003},
  archivePrefix = {arXiv},
  url       = {https://arxiv.org/abs/2209.03003}
}

@inproceedings{le_2023_mpot,
  author    = {Le, An T. and Chalvatzaki, Georgia and Biess, Armin and Peters, Jan R.},
  title     = {Accelerating Motion Planning via Optimal Transport},
  booktitle = {Advances in Neural Information Processing Systems},
  volume    = {36},
  year      = {2023},
  eprint    = {2309.15970},
  archivePrefix = {arXiv},
  url       = {https://arxiv.org/abs/2309.15970}
}

@inproceedings{nguyen_2025_flowmp,
  author    = {Nguyen, Khang and Le, An T. and Pham, Tien and Huber, Manfred and Peters, Jan and Vu, Minh Nhat},
  title     = {{FlowMP}: Learning Motion Fields for Robot Planning with Conditional Flow Matching},
  booktitle = {2025 IEEE/RSJ International Conference on Intelligent Robots and Systems},
  pages     = {11291--11297},
  year      = {2025},
  doi       = {10.1109/IROS60139.2025.11246537},
  eprint    = {2503.06135},
  archivePrefix = {arXiv},
  url       = {https://doi.org/10.1109/IROS60139.2025.11246537}
}

@article{carvalho_2025_mpd,
  author  = {Carvalho, Jo\~ao and Le, An T. and Kicki, Piotr and Koert, Dorothea and Peters, Jan},
  title   = {Motion Planning Diffusion: Learning and Adapting Robot Motion Planning With Diffusion Models},
  journal = {IEEE Transactions on Robotics},
  volume  = {41},
  pages   = {4881--4901},
  year    = {2025},
  doi     = {10.1109/TRO.2025.3593109},
  eprint  = {2412.19948},
  archivePrefix = {arXiv},
  url     = {https://doi.org/10.1109/TRO.2025.3593109}
}

@misc{nguyen_2025_xflowmp,
  author       = {Nguyen, Khang and Vu, Minh Nhat},
  title        = {{XFlowMP}: Task-Conditioned Motion Fields for Generative Robot Planning with Schr{\"o}dinger Bridges},
  year         = {2025},
  eprint       = {2512.00022},
  archivePrefix = {arXiv},
  primaryClass = {cs.RO},
  url          = {https://arxiv.org/abs/2512.00022},
  note         = {Preprint}
}

@article{zucker_2013_chomp,
  author  = {Zucker, Matt and Ratliff, Nathan and Dragan, Anca D. and Pivtoraiko, Mihail and Klingensmith, Matthew and Dellin, Christopher M. and Bagnell, J. Andrew and Srinivasa, Siddhartha},
  title   = {{CHOMP}: Covariant Hamiltonian Optimization for Motion Planning},
  journal = {The International Journal of Robotics Research},
  volume  = {32},
  number  = {9--10},
  pages   = {1164--1193},
  year    = {2013},
  doi     = {10.1177/0278364913488805},
  url     = {https://doi.org/10.1177/0278364913488805}
}

@article{schulman_2014_trajopt,
  author  = {Schulman, John and Duan, Yan and Ho, Jonathan and Lee, Alex and Awwal, Ibrahim and Bradlow, Henry and Pan, Jia and Patil, Sachin and Goldberg, Ken and Abbeel, Pieter},
  title   = {Motion Planning with Sequential Convex Optimization and Convex Collision Checking},
  journal = {The International Journal of Robotics Research},
  volume  = {33},
  number  = {9},
  pages   = {1251--1270},
  year    = {2014},
  doi     = {10.1177/0278364914528132},
  url     = {https://doi.org/10.1177/0278364914528132}
}

@inproceedings{zhou_2020_fast_planner,
  author    = {Zhou, Boyu and Gao, Fei and Pan, Jie and Shen, Shaojie},
  title     = {Robust Real-Time {UAV} Replanning Using Guided Gradient-Based Optimization and Topological Paths},
  booktitle = {2020 IEEE International Conference on Robotics and Automation},
  pages     = {1208--1214},
  year      = {2020},
  doi       = {10.1109/ICRA40945.2020.9196996},
  url       = {https://doi.org/10.1109/ICRA40945.2020.9196996}
}

@article{zhou_2021_ego_planner,
  author  = {Zhou, Xin and Wang, Zhepei and Ye, Hongkai and Xu, Chao and Gao, Fei},
  title   = {{EGO-Planner}: An {ESDF}-Free Gradient-Based Local Planner for Quadrotors},
  journal = {IEEE Robotics and Automation Letters},
  volume  = {6},
  number  = {2},
  pages   = {478--485},
  year    = {2021},
  doi     = {10.1109/LRA.2020.3047728},
  eprint  = {2011.00416},
  archivePrefix = {arXiv},
  url     = {https://doi.org/10.1109/LRA.2020.3047728}
}

@article{zhou_2021_raptor,
  author  = {Zhou, Boyu and Pan, Jie and Gao, Fei and Shen, Shaojie},
  title   = {RAPTOR: Robust and Perception-Aware Trajectory Replanning for Quadrotor Fast Flight},
  journal = {IEEE Transactions on Robotics},
  volume  = {37},
  number  = {6},
  pages   = {1992--2009},
  year    = {2021},
  doi     = {10.1109/TRO.2021.3071527},
  url     = {https://doi.org/10.1109/TRO.2021.3071527}
}

@inproceedings{oleynikova_2017_voxblox,
  author    = {Oleynikova, Helen and Taylor, Zachary and Fehr, Marius and Siegwart, Roland and Nieto, Juan},
  title     = {Voxblox: Incremental {3D} {ESDF} for On-Board {MAV} Planning},
  booktitle = {2017 IEEE/RSJ International Conference on Intelligent Robots and Systems},
  pages     = {1366--1373},
  year      = {2017},
  doi       = {10.1109/IROS.2017.8202315},
  url       = {https://doi.org/10.1109/IROS.2017.8202315}
}

@inproceedings{han_2019_fiesta,
  author    = {Han, Luxin and Gao, Fei and Zhou, Boyu and Shen, Shaojie},
  title     = {{FIESTA}: Fast Incremental Euclidean Distance Fields for Online Motion Planning of Aerial Robots},
  booktitle = {2019 IEEE/RSJ International Conference on Intelligent Robots and Systems},
  pages     = {4423--4430},
  year      = {2019},
  doi       = {10.1109/IROS40897.2019.8968199},
  url       = {https://doi.org/10.1109/IROS40897.2019.8968199}
}

@article{williams_2017_mppi,
  author  = {Williams, Grady and Aldrich, Alec and Theodorou, Evangelos A.},
  title   = {Model Predictive Path Integral Control: From Theory to Parallel Computation},
  journal = {Journal of Guidance, Control, and Dynamics},
  volume  = {40},
  number  = {2},
  pages   = {344--357},
  year    = {2017},
  doi     = {10.2514/1.G001921},
  eprint  = {1509.01149},
  archivePrefix = {arXiv},
  url     = {https://doi.org/10.2514/1.G001921}
}

@article{deboer_2005_cem,
  author  = {de Boer, Pieter-Tjerk and Kroese, Dirk P. and Mannor, Shie and Rubinstein, Reuven Y.},
  title   = {A Tutorial on the Cross-Entropy Method},
  journal = {Annals of Operations Research},
  volume  = {134},
  pages   = {19--67},
  year    = {2005},
  doi     = {10.1007/s10479-005-5724-z},
  url     = {https://doi.org/10.1007/s10479-005-5724-z}
}

@inproceedings{yang_2023_iplanner,
  author    = {Yang, Fan and Wang, Chen and Cadena, Cesar and Hutter, Marco},
  title     = {iPlanner: Imperative Path Planning},
  booktitle = {Proceedings of Robotics: Science and Systems XIX},
  year      = {2023},
  doi       = {10.15607/RSS.2023.XIX.064},
  eprint    = {2302.11434},
  archivePrefix = {arXiv},
  url       = {https://doi.org/10.15607/RSS.2023.XIX.064}
}

@inproceedings{kicki_2026_lp_mppi,
  author    = {Kicki, Piotr},
  title     = {{LP-MPPI}: Low-Pass Filtering for Efficient Model Predictive Path Integral Control},
  booktitle = {2026 IEEE International Conference on Robotics and Automation},
  pages     = {13271--13278},
  year      = {2026},
  doi       = {10.1109/ICRA57385.2026.11695853},
  eprint    = {2503.11717},
  archivePrefix = {arXiv},
  url       = {https://doi.org/10.1109/ICRA57385.2026.11695853}
}
\end{document}